\documentclass[10pt,twocolumn,letterpaper]{article}

\usepackage{cvpr}      %

\usepackage{cuted} %

\usepackage{currfile} %

\usepackage{caption} %

\newcommand{\comment}[1]{{\color{red}#1}}

\renewcommand{\comment}[1]{}

\usepackage{multirow}
\usepackage{float}
\makeatletter
\renewcommand\paragraph{\@startsection{paragraph}{4}{\z@}%
  {0.4ex}{-1em}{\normalfont\normalsize\bfseries}}
\makeatother
\newcommand{\ours}{\mbox{R-CSD}\xspace}
\newcommand{\recovery}{\mbox{E-CSD}\xspace}
\newcommand{\infra}{AlpaGym\xspace}
\newcommand{\aEdge}{A2E\xspace}
\newcommand{\aVLA}{A2E\xspace}
\newcommand{\tfFlow}{TF-PAI-flow\xspace}
\newcommand{\challengeScore}{scene score\xspace}

\usepackage{colortbl}
\definecolor{resultbetter}{HTML}{E4F0E6}
\definecolor{resultworse}{HTML}{F6E3E1}
\definecolor{statusfinal}{HTML}{247457}
\definecolor{statusrunning}{HTML}{24638E}
\definecolor{statusreview}{HTML}{A96700}

\newcommand{\std}[1]{\ensuremath{\,\pm\,}#1}

\newcommand{\refrow}[1]{\textcolor{gray}{#1}}
\newcommand{\tablescale}{0.9}
\newcommand{\tablebox}[1]{\scalebox{\tablescale}{#1}}

\definecolor{cvprblue}{rgb}{0.21,0.49,0.74}

\usepackage[pagebackref,breaklinks,colorlinks,allcolors=cvprblue]{hyperref}

\def\confName{CVPR}
\def\confYear{2027}

\title{Closed-Loop Post-Training of Flow-Matching Policies for Autonomous Driving}

\author{
  Yuxiao Chen\textsuperscript{1}\thanks{These authors contributed equally to this work.},
  Maximilian Igl\textsuperscript{1}\footnotemark[1],
  Peter Karkus\textsuperscript{1}\footnotemark[1],
  Alexander Naumann\textsuperscript{1},
  Jef Packer\textsuperscript{1},\\
  Bertrand Douillard\textsuperscript{1},
  Michael Watson\textsuperscript{1},
  Lan Feng\textsuperscript{1,2},
  Boris Ivanovic\textsuperscript{1},
  Marco Pavone\textsuperscript{1,3}
  \\[0.5em]
  \textsuperscript{1}NVIDIA
  \qquad
  \textsuperscript{2}EPFL
  \qquad
  \textsuperscript{3}Stanford University
}

\begin{document}
\twocolumn[{%
\renewcommand\twocolumn[1][]{#1}%
\maketitle
\begin{center}
  \captionsetup{type=figure}
  \begin{subfigure}[b]{0.672\textwidth}
    \centering
    \includegraphics[width=\linewidth]{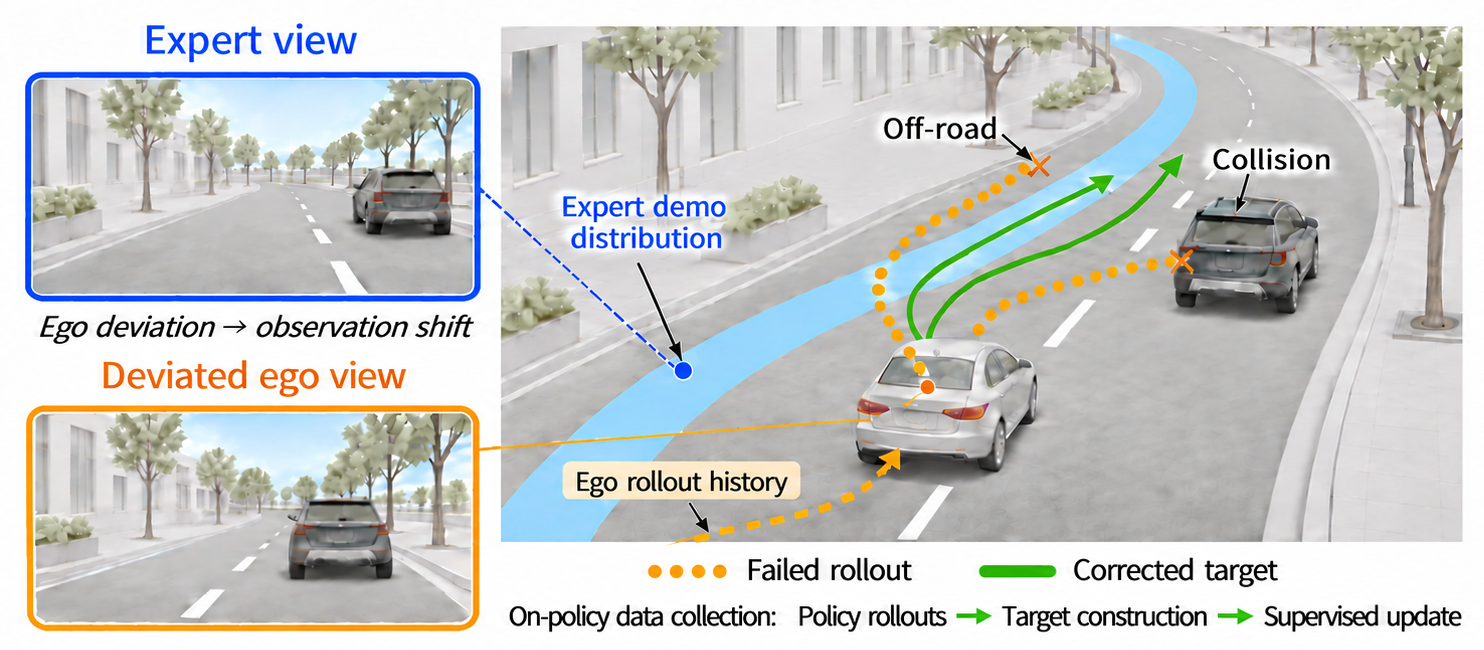}
    \caption{On-policy data collection and target construction.}
    \label{fig:teaser_scene}
  \end{subfigure}\hfill
  \begin{subfigure}[b]{0.31\textwidth}
    \centering
    \includegraphics[width=\linewidth]{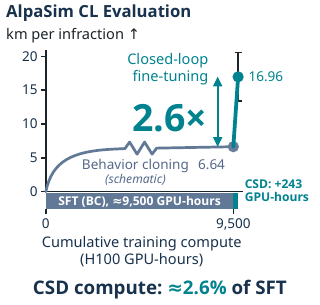}
    \caption{Distance per infraction versus compute.}
    \label{fig:teaser_plot}
  \end{subfigure}
  \caption{\ours demonstrates significant performance improvement from closed-loop training on top of a highly capable base AV policy trained with BC. It uses less than 3\% of the BC compute to achieve a 2.6$\times$ longer distance per infraction.
    An infraction is an at-fault collision or an off-road event, the error bar shows $\pm1$ standard deviation, and the \ours compute is additional to SFT.}
  \label{fig:teaser}
\end{center}
\vspace{0.5em}
}]
\begin{abstract}

End-to-end driving policies are mostly trained by behavior cloning (BC) with human data. When such
a policy drives on its own, small mistakes can take it into states its demonstrations
rarely cover, and errors compound. Closed-loop training addresses this mismatch but
remains rare for two reasons: scalable infrastructure is lacking, and
the training recipe is tricky, especially for flow-matching (FM) action heads widely used by the
strongest driving policies. We address both. First, we build a scalable, model-agnostic
closed-loop training infrastructure, supporting the high throughput needed for post-training 
large end-to-end AV policies such as VLAs.
Second, we show that strong FM policies can be post-trained effectively in closed loop, both with the policy-gradient method Flow-GRPO and with closed-loop supervised fine-tuning (CL-SFT).
We then introduce Corrected Self-Distillation (CSD), a new CL-SFT recipe that constructs target for self-distillation. In particular, one variant derives the target from expert demonstration, and we name it Expert CSD (\recovery). Another variant derives the target from customized rewards, and is named Reward CSD (\ours).
\ours checks the policy's own plans against scene geometry and recorded actor futures, repairs or retargets failed plans, and distills the policy with them.
In the AlpaSim simulator, \ours raises the average distance traveled per incident of Alpamayo 2 Edge, a 
strong base VLA policy, by 2.6$\times$ and improves the success rate in stop sign scenarios by 6$\times$ with
less than 3\% of the BC compute budget. The result shows that closed-loop training can unlock significant improvement
even over strong base AV policies after BC plateaus.

\end{abstract}
\section{Introduction}
\label{sec:intro}

Behavior cloning (BC) fits a driving policy to observations and actions from human
demonstrations~\cite{codevilla2018cil,chitta2023transfuser,bartoccioni2025vavam}. During deployment,
the policy interacts with the environment and can deviate from the expert demonstration distribution. %
Training only on the recording does not teach the policy how to recover from deviated states~\cite{ross2011dagger,bansal2019chauffeurnet,laskey2017dart}. 
Closed-loop training addresses
this distribution mismatch by collecting experience with the policy
itself~\cite{karkus2025beyondbc,garciacobo2025road,gao2025rad,li2026plannerrft}.

Closed-loop training for Autonomous Vehicles (AVs) has been studied for more than a decade, starting with early
works on object-level training~\cite{caesar2021nuplan,waymax}. Yet for modern end-to-end AV
policies, closed-loop training has turned out to be extremely challenging, and post-training strong flow-matching policies remains largely unexplored. The difficulties precluding this are multi-faceted.

First, closed-loop training of end-to-end AV policies is compute-intensive, because the simulator must render every camera frame the policy sees.
Early simulators such as CARLA~\cite{dosovitskiy2017carla} lack photorealism and leave a large sim-to-real gap.
Neural rendering with 3D Gaussian splatting (3DGS)~\cite{kerbl20233d} or video diffusion models~\cite{ho2022video} is far more realistic, but also more costly.
Together with physics, controller, and traffic simulation, this requires an asynchronous, distributed setup that uses the available compute efficiently.

Second, many state-of-the-art AV policies, including VLAs, generate actions with diffusion models, most commonly flow matching (FM), which are fast and accurate~\cite{intelligence2025pi_,wang2025alpamayo}.
Post-training FM policies with reinforcement learning (RL) remains an open problem, because RL requires action likelihoods that FM policies do not provide.
Workarounds such as Flow-GRPO~\cite{liu2025flowgrpo} and FPO++~\cite{yi2026fpopp} exist.
In our experiments Flow-GRPO improves strong pretrained policies, while FPO++ does not.
Closed-loop supervised fine-tuning (CL-SFT)~\cite{garciacobo2025road,zhang2025catk} avoids these workarounds altogether, training the policy with its native supervised loss on the states it visits in closed loop.
Existing CL-SFT methods have their own limits, however.
HG-DAgger~\cite{kelly2019hg} requires human demonstrations, and CAT-K~\cite{zhang2025catk} derives its targets from the recording, which restricts the training objective.

To address both challenges, we build a new closed-loop training infrastructure, \infra, and develop a new
training recipe based on CL-SFT. \infra uses AlpaSim~\cite{nvidia2025alpasim} as its
simulator, whose modular design makes policies, dynamics, controllers, renderers, and traffic models
for non-ego agents easy to customize.
We extend the LLM training framework Cosmos RL~\cite{nvidia2025cosmosrl} to orchestrate simulation, inference, and training for AV policies.
The infrastructure is model-agnostic, supporting the Alpamayo series~\cite{wang2025alpamayo} and TransFuser~\cite{chitta2023transfuser}, and new policies are easy to add.

On top of \infra, we develop a closed-loop training recipe that circumvents the
difficulties of RL with FM policies by building on CL-SFT. We propose Corrected Self-Distillation (CSD),
which fits the policy to targets built from its own plans at the states it visits, in two variants.
Expert CSD (\recovery) extends RoaD~\cite{garciacobo2025road} with targets that return to the recorded drive. While it significantly
improves nominal driving behavior, it cannot go beyond human behavior or optimize a custom reward.
Reward CSD (\ours) extends CL-SFT to reward optimization: it turns the policy's own
plans into supervised targets. \ours first derives trajectory
constraints from the target metrics, such as avoiding collisions, staying on the road, and stopping at stop signs. 
It then checks each plan sampled during rollout against these constraints, using
privileged scene information such as the map and the recorded trajectories of other agents. An
acceptable plan serves directly as a target. For a failed plan, a gradient-based correction
searches for a small, smooth perturbation that satisfies the constraints. 
If no correction succeeds, \ours retargets the failed plan to an acceptable plan from the same state. \ours fits
these targets with the policy's native behavior-cloning loss, without action likelihoods.
Corrections stay close to the original samples, which is intended to keep the policy close to the base model.

In AlpaSim, on 875 public evaluation scenes~\cite{nvidia2025physicalai}, \ours improves an already strong Alpamayo 2 Edge (\aVLA) policy, increasing the distance between at-fault incidents by 2.6$\times$ and outperforming Flow-GRPO and FPO++.
At stop signs, it raises stop-and-go success by 6$\times$.

\textbf{Our contributions are as follows:}
\begin{itemize}[leftmargin=*]
\item Our training infrastructure \infra fills the gap of a scalable, high-throughput closed-loop training pipeline for AV.
\item In addition to CL-SFT, we show that policy-gradient RL (Flow-GRPO) can also improve strong end-to-end flow-matching driving policies, including a VLA, trained on closed-loop rollouts with rendered sensors, which to our knowledge has not been shown before.
\item We propose Corrected Self-Distillation (CSD), a CL-SFT recipe with two variants: \recovery derives its targets from the expert recording and \ours from a custom reward. \ours achieves the highest overall driving score among all compared methods on both policies we study.
\item We will release \infra, our recipes, checkpoints, and over 30k scene reconstructions.
\end{itemize}

\section{Related Work}
\label{sec:related}

We fine-tune a pretrained camera-based driving policy in closed loop: the policy
drives in a simulator that renders its views, and these drives provide the training signal.
We review the policies, the methods that turn closed-loop drives into a training
signal, and the infrastructure that runs them.

\subsection{End-to-end driving policies}

End-to-end AV policies map sensor input to a trajectory plan or control without relying
on intermediate representations such as bounding boxes and lane lines.
Starting from early works such as ChauffeurNet~\cite{bansal2019chauffeurnet}, UniAD~\cite{hu2023uniad}, and
VADv2~\cite{jiang2024vadv2}, recent models replace single-mode regression
with generative heads~\cite{liao2025diffusiondrive,zheng2025diffusionplanner,yang2024diffusiones}.
Vision-language-action models (VLAs) build the policy on a pretrained
vision-language backbone~\cite{kim2024openvla}. The field is converging to the architecture
of VLM followed by a diffusion action expert, typical examples include $\pi_0$~\cite{black2024pi0}
and Alpamayo model series~\cite{wang2025alpamayo}. World Action Model (WAM) uses a similar structure, replacing
the VLM with a video world model~\cite{bartoccioni2025vavam}.
All the above are trained with behavior cloning, thus susceptible to the
open-loop closed-loop gap.

\subsection{Closed-loop training recipe}
In closed-loop training, the recording is no longer available as the training target.
Reinforcement learning (RL) converts a reward to the training signal.
Early RL works for driving run on object-level states, where simulation is
cheap~\cite{nocturne,waymax,gpudrive,charraut2025vmax,metadrive}:
GigaFlow~\cite{gigaflow} trains robust policies by self-play,
CaRL~\cite{jaeger2025carl} shows that a simple reward scales with compute,
and CarPlanner~\cite{carplanner} and PlannerRFT~\cite{li2026plannerrft}
apply RL to autoregressive and diffusion planners. End-to-end policies must
render the new view at every step. Roach~\cite{roach} distills a privileged
RL coach into a camera policy, RAD~\cite{gao2025rad,gao2026rad} runs RL in
reconstructed Gaussian-splatting scenes, World Engine~\cite{li2026worldengine} post-trains planners with RL in such scenes with generated traffic variations, and
Gigapixel~\cite{rowe2026gigapixel} and Pictura~\cite{yin2026pictura} scale
self-play to rendered perspective views.

\textbf{Critic or group.} RL relies on advantage, the relative reward difference
to a baseline, which can come from various sources.
PPO~\cite{schulman2017ppo} with GAE~\cite{schulman2016gae} learns a value
function as baseline, but the critic can be tricky to learn from the same sparse,
rare-event returns. GRPO~\cite{shao2024deepseekmath}
and variants such as RLOO~\cite{ahmadian2024rloo} and DAPO~\cite{yu2025dapo}
drop the critic and normalize rewards within
a group of samples from the same state or scene, at the price of lower data efficiency
and higher noise from the advantage estimation.

\textbf{Action heads.} Once advantage is computed, policy gradient method generates the
loss by computing the log likelihood of the action. For discrete actions
~\cite{brohan2023rt2,hwang2024emma,jiang2024vadv2}, the logits are directly
predicted, and for Gaussian heads, logits are reduced to L2 distance~\cite{jaeger2025carl,yin2026pictura}.
Diffusion and flow heads~\cite{diffusionpolicy,lipman2023flowmatching} sample
actions through a multi-step process.
DDPO~\cite{black2023ddpo} and DPPO~\cite{ren2024dppo} treat the denoising
chain as an MDP with per-step Gaussian likelihoods;
Flow-GRPO~\cite{liu2025flowgrpo} converts the ODE sampler into an SDE,
ReinFlow~\cite{zhang2025reinflow} injects learned noise, and
$\pi_{\mathrm{RL}}$~\cite{chen2025pirl} applies both to VLAs.
FPO(++)~\cite{mcallister2025fpo,yi2026fpopp} replaces the likelihood ratio by a ratio of
FM losses. Others keep the sampler fixed and
learn a policy over its source noise~\cite{wagenmaker2025dsrl} or an
additive edit~\cite{dong2025expo}, or move sampled actions along a critic
gradient and refit the generative
policy~\cite{wang2023diffusionql,yang2023dipo,lei2026rldt}.

\textbf{Closed-loop supervised targets.} Supervised fine-tuning is the other route, provided a target can be produced
at the state the policy reached.
DAgger~\cite{ross2011dagger} queries an expert for one; in driving the expert
is usually a model with privileged information. Learning by
Cheating~\cite{chen2019lbc} and Roach~\cite{roach} distill such a teacher
into a camera student, World on Rails~\cite{worldonrails} distills action
values computed on the log, DriveZero~\cite{he2026drivezero} trains the
teacher by RL in worlds built from logs and distills it on logged frames.
OPTED~\cite{dacol2026opted} post-trains camera-based end-to-end driving policies
by distilling an RL-trained privileged teacher that uses vectorized inputs.
The teacher can also be an optimizer applied to
the policy's own proposal: guided policy search~\cite{levine2016gps} and
PLATO~\cite{kahn2017plato} fit the policy to trajectory-optimization or MPC
solutions that are kept close to it, expert iteration~\cite{anthony2017exit}
imitates search-improved decisions, and for diffusion policies
MODIP~\cite{elasri2026modip} improves sampled action sequences by MPC in a
world model and PA-RL~\cite{mark2024parl} by re-ranking and gradient steps
under a critic, before regressing the policy onto the improved actions.
A target derived from the recording is usable when the rollout is steered
to stay near it~\cite{garciacobo2025road,zhang2025catk}.

\subsection{Closed-loop training infrastructure}
Closed-loop training infrastructure includes both the simulator and the training infra on top of it.
For a camera-based end-to-end policy,
the simulator must render what the policy would see. We refer interested readers
to the survey paper~\cite{karkus2025beyondbc} for a detailed review.

 Existing closed-loop training pipelines are mostly designed for RL.
Early RL infrastructure was built around CPU-bound simulators and small
policies: IMPALA~\cite{espeholt2018impala}, Ape-X~\cite{horgan2018apex},
SEED RL~\cite{espeholt2020seed}, and RLlib~\cite{liang2018rllib} scale out
to many CPU actors around a single learner. Modern RL infrastructure serves
LLM post-training, where rollout engines and trainers are both GPU-heavy
and must share devices and
weights~\cite{sheng2024hybridflow,hu2024openrlhf,fu2025areal,nvidia2025cosmosrl},
and infrastructure for physical AI, which adds a simulator to that loop, has
only recently started to
emerge~\cite{isaaclab2026,yu2025rlinf,zang2025rlinfvla,chen2025pirl}.

\section{Background}
\label{sec:background}

A driving policy $\pi_\theta$ receives an observation $o$ and samples a plan $a$, a sequence of
future waypoints or controls.
In closed loop, the policy drives in a simulator: the simulator follows the plan, renders the next observation, and the policy plans again.
Each scene is reconstructed from a recorded human drive, the \emph{recording}.

\paragraph{Flow-matching policies.}
A flow-matching policy draws Gaussian noise $z$${}\sim\mathcal{N}(0,I)$
and integrates the ODE $\mathrm{d}x_\tau/\mathrm{d}\tau=v_\theta(x_\tau,\tau\mid o)$
from $x_0=z$ to the plan $a=x_1$ over flow time $\tau\in[0,1]$~\cite{lipman2023flowmatching}.
Pretraining fits the velocity field to demonstrations $y$ with
flow-matching loss
\begin{equation}\label{eq:fm_loss}
  \ell_\theta(z,y;o)=\mathbb{E}_{\tau\sim q}
  \left\|v_\theta(x_\tau,\tau\mid o)-(y-z)\right\|_2^2,
\end{equation}
where $x_\tau=(1-\tau)z+\tau y$ and $q$ samples flow time.
Note that the ODE is deterministic, and the likelihood $\pi_\theta(a\mid o)$ is intractable.

\paragraph{Policy gradients for flow matching.}
Flow-GRPO and FPO adapt PPO's clipped surrogate~\cite{schulman2017ppo}
$\psi(\rho,A)=\min\!\big(\rho A,\operatorname{clip}(\rho,1-\varepsilon,1+\varepsilon)A\big)$,
with advantage $A$ of a sampled plan $a$ and likelihood ratio $\rho$ between
current and sampling policy $\pi_{\theta_{\text{old}}}$; they differ in how
$\rho$ is obtained. Flow-GRPO~\cite{liu2025flowgrpo} turns the ODE sampler
into an SDE with the same marginals, so each denoising step $x_n\to x_{n+1}$
has a Gaussian likelihood $\pi_\theta(x_{n+1}\mid x_n,o)$, and maximizes
\begin{equation}
\resizebox{1\columnwidth}{!}{$
  \frac{1}{N}\sum_{n=0}^{N-1}
  \Big[\psi\big(\rho_n,A\big)-\lambda D_{\mathrm{KL}}\big(\pi_\theta\,\|\,\pi_{\text{ref}}\big)\Big],
  \quad
  \rho_n=\frac{\pi_\theta(x_{n+1}\mid x_n,o)}{\pi_{\theta_{\text{old}}}(x_{n+1}\mid x_n,o)}.
$}
\label{eq:flowgrpo}
\end{equation}

FPO~\cite{mcallister2025fpo} keeps the ODE sampler and replaces the
log-likelihood by the FM loss: for $M$ draws of noise $z_m$ and time
$\tau_m$, $\xi^{(m)}_\theta=\|v_\theta(x_{\tau_m},\tau_m\mid o)-(a-z_m)\|_2^2$
with $x_{\tau_m}=(1-\tau_m)z_m+\tau_m a$, averaged into one ratio per plan.
FPO++~\cite{yi2026fpopp} clips each draw separately,
\begin{equation}
  \sum_{m=1}^{M}\psi\big(\rho_m,A\big),\quad
  \rho_m=\exp\!\big(\xi^{(m)}_{\theta_{\text{old}}}-\xi^{(m)}_\theta\big),
  \label{eq:fpopp}
\end{equation}
optionally with an asymmetric trust region for negative $A$.

The advantage $A$ can come from a learned value function, as in PPO, or from a
group of plans sampled at the same input after normalization, as in GRPO~\cite{shao2024deepseekmath}.

\paragraph{Closed-loop supervised fine-tuning.}
CL-SFT~\cite{zhang2025catk,garciacobo2025road} keeps the pretraining loss
$\ell_\theta$ and changes the data: it uses a target
constructor $\mathcal{T}(o, a)$ that generates the target $y$ from the observation $o$ and plan $a$
instead of relying on expert demonstration.
For FM policies, CL-SFT minimizes
\begin{equation}
  \mathcal{L}(\theta)=\mathbb{E}_{(o,a)\sim d_{\pi_\theta}}\,
  \mathbb{E}_{y\sim\mathcal{T}(o,a),z\sim \mathcal{N}(0,I)}
  \left[\ell_\theta(z,y;o)\right],
  \label{eq:clsft}
\end{equation}
where $d_{\pi_\theta}$ is the distribution of states and action pairs generated by the current
policy in closed loop, $z$ is randomly sampled noise.
The update needs no action likelihoods, importance ratios, or learned value
function, and it changes neither the policy architecture nor its sampler.
CL-SFT methods differ in their target constructor, as reviewed in Section \ref{sec:related}.
In particular, CAT-K~\cite{zhang2025catk} uses recording-guided sampling to stay close to the recording, and
the target at each visited state is the single-step action that returns to the recorded trajectory.
RoaD~\cite{garciacobo2025road} adapts this scheme to policies that output
continuous plans and have no known inverse dynamics.
It samples $K$ plans and executes the one closest to the recorded ego poses $h=(h_1,\ldots,h_H)$ at the plan waypoint times, $k^\star=\arg\min_k d(a^k,h)$ for a distance $d$.
As target, RoaD uses the driven continuation of the steered rollout
instead of a recovery action.

\section{Method}
\label{sec:method}

\subsection{Overview}
\label{sec:overview}

We fine-tune pretrained FM policies with CL-SFT
(Eq.~\ref{eq:clsft}) and propose Corrected Self-Distillation (CSD) with two target constructors.
Expert Corrected Self-Distillation (\recovery) extends the expert-guided method RoaD~\cite{garciacobo2025road}.
Like RoaD, it biases the rollout toward the recorded human drive, but it
trains on a blended trajectory back to the recording rather than on the driven
continuation.
Expert targets, however, cannot go beyond human behavior and do not accept
a custom reward. Reward Corrected Self-Distillation (\ours) therefore takes the policy's own
plans as targets and corrects those that violate the rules derived from the reward, here the \challengeScore (\cref{sec:setup}).

Both methods collect fresh rollouts with the current policy at every training
step, fit them with the policy's pretraining loss $\ell_\theta$ for $E$ passes, and then discard them. For
camera-based policies, such online training requires sensor simulation at
scale, which \infra provides (Appendix~\ref{sec:infra}).
Online collection outperforms
training on a fixed capture for all three CL-SFT methods
(Table~\ref{tab:freshness}).

\paragraph{Rollouts.}
A \emph{tick} is one policy inference at a visited state.
At each tick, the policy samples a \emph{plan group} of $K$ plans $a^1,\ldots,a^K$ from
source noises $z^1,\ldots,z^K$ scaled by $\eta$ and executes one of them. \ours randomly samples a plan for execution in closed-loop.
\recovery follows RoaD's rollout strategy, selecting
the plan closest to the recorded human drive, which keeps its rollouts
near the recording.

\paragraph{Target construction.}
A target constructor $\mathcal{T}$ maps each observation and plan pair to a
target plan $y$. Ticks without enough recorded future to
construct targets are discarded. \recovery uses \emph{expert targets}
(\cref{sec:recovery}), which return to the recorded drive regardless of the
reward. \ours uses \emph{reward targets} (\cref{sec:csd}): a trajectory
optimizer repairs each plan that violates the rules derived from the reward, or the plan is retargeted to an acceptable one.
\Cref{fig:training_targets} illustrates both target types.
Both are \emph{single-turn}: the targets of a tick depend only on its plan group and the recording.
\emph{Multi-turn} targets, as in RoaD, depend on the trajectory driven afterwards.
\cref{tab:hyperparameters} lists all hyperparameter values.

\subsection{Expert targets (\recovery)}
\label{sec:recovery}

\paragraph{Target construction and update.}
For every waypoint $t$ of the executed plan $a=a^{k^\star}$, the expert target $\mathcal{T}(o,a)=\bar a$ is defined as
\begin{equation}
  \bar a_t=(1-\beta_t)\,a_t+\beta_t\,h_t,
  \label{eq:blend}
\end{equation}
where $h_t$ is the expert recording and the blending coefficient $\beta_t$ is defined as
\begin{equation}
  \beta_t=3s_t^2-2s_t^3,\qquad s_t=\min\big((t-1)/(N_b-1),1\big),
  \label{eq:smoothstep}
\end{equation}
where $N_b$ is the number of blend waypoints.
This cubic blend has zero slope at both ends, so the speed stays continuous at the handover to the recording.
Two variants isolate the components.
\recovery without CAT-K ($K{=}1$, Table~\ref{tab:ablations}) removes the biased selection during rollouts.
RoaD (Table~\ref{tab:nominal}) targets the driven continuation instead of $\bar a$.

\subsection{Reward targets (\ours)}
\label{sec:csd}

\begin{figure}[t]
  \centering
  \begin{subfigure}[t]{\columnwidth}
    \centering
    \includegraphics[width=\linewidth]{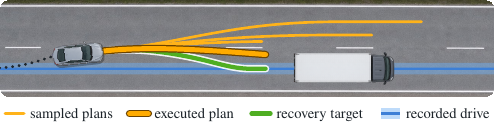}
    \caption{Expert targets blend the executed plan onto the recorded drive.}
    \label{fig:recovery_targets}
  \end{subfigure}\par\smallskip
  \begin{subfigure}[t]{\columnwidth}
    \centering
    \includegraphics[width=\linewidth]{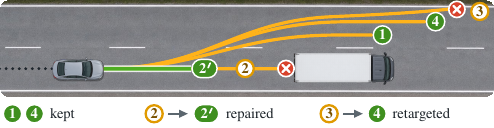}
    \caption{Reward targets keep, repair or retarget the sampled plans.}
    \label{fig:csd_targets}
  \end{subfigure}
  \caption{\textbf{Training targets at a visited state.}
    (a) \recovery samples $K$ plans and executes the one closest to the recorded drive.
    Its target starts on the executed plan and blends onto the recording within $N_b$ waypoints.
    (b) \ours keeps the acceptable plans 1 and 4, repairs the colliding plan 2 into the checked target $2'$, and retargets plan 3, which leaves the road, to plan 4.
    }
  \label{fig:training_targets}
\end{figure}

Reward Corrected Self-Distillation (\ours) constructs targets from the policy's own
plans.
Figure~\ref{fig:csd_targets} illustrates correction and retargeting.
Our recipe samples $K$ plans and
continues the drive with one uniformly drawn plan.
\ours has three steps: \emph{checking} tests each plan against the reward-derived rules, \emph{correction} repairs the violating ones, and \emph{target construction} builds the supervised targets from the acceptable and the repaired plans.

\paragraph{Checking.}
We check each plan over a window of waypoints that ends at a fixed
horizon or with the recording, against the recorded futures of the other
agents. There are four rules $j\in\{\text{act},\text{road},\text{cor},\text{prog}\}$.
The slack $\sigma^j_t(a)$ of a plan $a$ at waypoint $t$ is, in this order, the clearance of the ego footprint from the other agents, its signed
distance from the road edge, its distance from the boundary of a corridor
of half-width $w$ around the recorded path, and its progress beyond the required progress (Appendix~\ref{sec:corrector_details}). A plan is \emph{acceptable}, $a\in\mathcal{A}$, if all slacks
are non-negative, as evaluated exactly by the simulator's
scorer.\footnote{Contacts from behind do not count, since recorded traffic
does not react to the ego.}
Each rule $j$ is also equipped with a margin $m^\star_j$ (Appendix~\ref{sec:corrector_details}).
The checker sends a plan to the corrector if it is not acceptable, or if
a slack falls below its margin.
\paragraph{Correction.}
The corrector represents a plan by controls $u\in\mathbb{R}^{H\times2}$
(normalized acceleration and curvature) that a unicycle model $D$ decodes from
the current ego state. Plans in another action space, such as waypoints, are first converted to these controls. For a sent plan with controls $u^k$, it optimizes
a smooth perturbation $Bc$, with a Bernstein basis $B\in\mathbb{R}^{H\times n_c}$
and control points $c\in\mathbb{R}^{n_c\times2}$:
\begin{equation}
  \begin{aligned}
  \mathcal{J}(c)={}&\textstyle\sum_{j}\sum_{t}
      \big[m^\star_j-\sigma^j_t(\tilde a^k)\big]_+
      +\mathcal{R}(c,\tilde a^k),
  \end{aligned}
  \label{eq:correction}
\end{equation}
where $\tilde a^k=D(u^k+Bc)$ is the corrected plan. The
first term penalizes every slack that falls short of its margin.
The optimizer can relax a margin that the scene cannot provide (Appendix~\ref{sec:corrector_details}). The regularizer
\begin{equation*}
  \begin{aligned}
  \mathcal{R}={}&\textstyle\lambda_\delta\sum_t\delta_t(\tilde a^k)^2
    +\lambda_u\|Bc\|^2\\
    &\textstyle+\lambda_s\|\Delta_t Bc\|^2
    +\lambda_v\sum_t[\underline{v}-v_t(\tilde a^k)]_+^2
  \end{aligned}
\end{equation*}
keeps $\tilde a^k$ close to the lateral path of the sampled plan ($\delta_t$), keeps
the control change small and smooth, and prevents reversing ($v_t$ is the
speed, $\underline{v}$ a minimum speed). We run $S$ Adam steps. Appendix~\ref{sec:corrector_details} gives the full procedure. The correction $\tilde a^k$ is accepted if $\tilde a^k\in\mathcal{A}$ and it does not
reverse. The margins are targets, not requirements.

\paragraph{Target construction.}
We split the plans of a tick into the
\emph{bad} set $\mathcal{B}$ of plans that
violate a rule or lack the road or corridor margin, and the \emph{good} set
$\mathcal{G}$ of the others. The \emph{positive} set
$\mathcal{P}=\mathcal{G}\cup\{a^k\in\mathcal{B}|\tilde a^k\text{ accepted}\}$
adds the bad plans with an accepted repair.
A flow-matching example pairs a noise with a target.
\ours pairs the noise that produced a bad plan with a better plan, so the policy learns to map this noise to the better plan.
Each plan receives the
target
\begin{equation}
  y^k=\begin{cases}
    \tilde a^k & \text{if }\tilde a^k\text{ is accepted},\\
    a^k & \text{else if }a^k\in\mathcal{G},\\
    y^{k'},\ a^{k'}\sim\mathcal{U}(\mathcal{P}) & \text{else},
  \end{cases}
  \label{eq:targets}
\end{equation}
and the source $\hat z^k$, which is fresh noise $\hat z^k\sim\mathcal{N}(0,I)$
if $y^k=a^k$ and its own source noise $z^k$ otherwise.
In the last case, a bad plan without an accepted repair takes the target of a plan drawn uniformly from $\mathcal{P}$.
Repair and
retargeting thus change a sampled noise-to-plan mapping, while unchanged
self-targets reinforce good plans from new noise.
We train only on ticks that contain a bad plan to learn from
($\mathcal{B}\neq\emptyset$) and an acceptable plan to learn toward
($\mathcal{P}\neq\emptyset$). Ticks in which every plan is
good, or in which every plan is bad and none is repaired, are
discarded.
\ours draws scenes with more training signal more often, which we call \emph{difficulty weighting} (Appendix~\ref{sec:corrector_details}).
Since every target lies in $\mathcal{A}$,
the targets follow the rules, and so the reward: changing the rules changes what the policy is
trained toward.

\paragraph{Supervised update.}
With the sources and targets of Eq.~\ref{eq:targets}, \ours{} applies
Eq.~\ref{eq:clsft} to all plans of a tick:
\begin{equation}
\resizebox{1\columnwidth}{!}{$
  \mathcal{L}_{\text{\ours}}(\theta)=\mathbb{E}_{o}\Big[
  \mathbb{E}_{a^k\sim\mathcal{B}}\,\ell_\theta(\hat z^k,y^k;o)
  +\alpha\,\mathbb{E}_{a^k\sim\mathcal{G}}\,\ell_\theta(\hat z^k,y^k;o)
  \Big],$}
  \label{eq:objective}
\end{equation}
where $y^k$ and $\hat z^k$ are the target and the source of plan $a^k$, and
$\ell_\theta$ is the policy's own pretraining loss.
The second term is zero when $\mathcal{G}=\emptyset$. Separate expectations
keep the number of
good self-pairs from determining the repair signal's weight.

\paragraph{Comparison of the two target constructors.}
Reward targets are defined by the reward. They need a reward that is
expressed as rules over scene geometry and actor futures, and an optimizer
that repairs plans under these rules. In return, the policy is trained
toward the behavior that the reward and the evaluation measure, and a
changed reward changes the targets.
Expert targets need neither a reward nor an optimizer. They are defined by
the recording, whose validity limits the supervision: they cannot teach
behavior that the recording does not contain, and they do not respond to a
change of the reward.

\section{Experiments}
\label{sec:experiments}

We run comprehensive experiments and analyze different post-training paradigms.
We compare single-turn RL with open-loop forecast rewards using Flow-GRPO~\cite{liu2025flowgrpo} and FPO++~\cite{yi2026fpopp}, with CL-SFT recipes of RoaD~\cite{garciacobo2025road}, our \recovery method, and the newly proposed \ours.

\begin{table*}[t]
\centering
\setlength{\tabcolsep}{5pt}
\tablebox{\scalebox{0.8}{%
\begin{tabular}{lccccccccc}
\toprule
Method & States & Target & Score$\uparrow$ & km/Inf.$\uparrow$ & Coll.\,\%$\downarrow$ & Off.\,\%$\downarrow$ & Corridor\,\%$\downarrow$ & Progress\,\%$\uparrow$ & GPU Hours$\downarrow$ \\
\midrule
\refrow{Alpamayo1.5-10B~\cite{nvidia2026alpamayo15}} & -- & -- & \refrow{0.761\std{0.007}} & \refrow{4.14\std{0.35}} & \refrow{1.3\std{0.1}} & \refrow{2.7\std{0.2}} & \refrow{15.7\std{0.5}} & \refrow{84.9\std{0.1}} & -- \\
\refrow{Alpamayo2-34B~\cite{nvidia2026alpamayo2super}} & -- & -- & \refrow{0.734\std{0.006}} & \refrow{2.44\std{0.00}} & \refrow{1.9\std{0.2}} & \refrow{4.6\std{0.2}} & \refrow{15.5\std{0.7}} & \refrow{84.2\std{0.3}} & -- \\
\aEdge (base) & -- & -- & 0.893\std{0.002} & 6.64\std{0.42} & 1.0\std{0.1} & 1.8\std{0.1} & 6.5\std{0.2} & 88.4\std{0.2} & -- \\
SFT real images & GT & GT & 0.885\std{0.003} & 5.92\std{0.31} & 0.9\std{0.3} & 2.3\std{0.1} & 6.9\std{0.2} & 88.8\std{0.1} & 55.6 \\
SFT rendered images & GT & GT & 0.899\std{0.006} & 7.44\std{1.42} & 0.9\std{0.1} & 1.7\std{0.4} & 6.1\std{0.2} & 88.6\std{0.1} & 38 \\
FPO++~\cite{yi2026fpopp} & CL & Reward & 0.884\std{0.003} & 7.62\std{0.45} & 0.7\std{0.1} & 1.7\std{0.2} & 7.4\std{0.4} & 87.3\std{0.1} & 333 \\
Flow-GRPO~\cite{liu2025flowgrpo} & CL & Reward & 0.924\std{0.001} & 12.47\std{2.29} & 0.8\std{0.2} & 0.8\std{0.1} & 4.9\std{0.1} & 89.0\std{0.0} & 410 \\
RoaD~\cite{garciacobo2025road} & Guided-CL & GT & 0.901\std{0.008} & 11.15\std{1.91} & 0.5\std{0.1} & 1.2\std{0.2} & 5.2\std{0.5} & 87.9\std{0.2} & 358 \\
\textbf{\recovery (ours)} & Guided-CL & GT & 0.914\std{0.010} & \textbf{17.53}\std{5.46} & \textbf{0.3}\std{0.1} & 0.9\std{0.4} & \textbf{3.5}\std{0.5} & 88.3\std{1.7} & 346 \\
\textbf{\ours (ours)} & CL & Reward & \textbf{0.939}\std{0.003} & 16.96\std{3.60} & 0.7\std{0.1} & \textbf{0.5}\std{0.1} & 4.2\std{0.1} & \textbf{89.3}\std{0.7} & 243 \\
\midrule

\refrow{TF-LTFv6 (AlpaSim default)~\cite{nguyen2025lead}} & -- & -- & \refrow{0.504\std{0.002}} & \refrow{0.65\std{0.01}} & \refrow{9.4\std{0.2}} & \refrow{5.6\std{0.3}} & \refrow{11.9\std{0.3}} & \refrow{73.2\std{0.1}} & -- \\
\tfFlow (base)~\cite{kesai2026py123dgarage} & -- & -- & 0.876\std{0.002} & 4.89\std{0.48} & 1.4\std{0.1} & 2.1\std{0.3} & 1.4\std{0.2} & 82.5\std{0.1} & -- \\
SFT real images & GT & GT & 0.878\std{0.007} & 4.73\std{0.77} & 1.5\std{0.2} & 2.2\std{0.3} & 1.4\std{0.1} & 82.8\std{0.0} & 3.2 \\
SFT rendered images & GT & GT & 0.918\std{0.003} & 5.56\std{0.67} & 1.4\std{0.2} & 1.9\std{0.2} & 1.4\std{0.0} & 86.3\std{0.1} & 1.6 \\
FPO++~\cite{yi2026fpopp} & CL & Reward & 0.876\std{0.001} & 4.28\std{0.20} & 1.7\std{0.2} & 2.2\std{0.3} & 1.6\std{0.1} & 83.1\std{0.2} & 205 \\
Flow-GRPO~\cite{liu2025flowgrpo} & CL & Reward & 0.896\std{0.002} & 5.19\std{0.13} & 1.5\std{0.1} & 1.8\std{0.1} & 1.4\std{0.0} & 84.2\std{0.1} & 192 \\
RoaD~\cite{garciacobo2025road} & Guided-CL & GT & 0.934\std{0.003} & 7.19\std{0.66} & 1.4\std{0.2} & 1.3\std{0.3} & \textbf{0.8}\std{0.2} & 88.4\std{0.4} & 154 \\
\textbf{\recovery (ours)} & Guided-CL & GT & 0.936\std{0.009} & \textbf{8.00}\std{0.61} & \textbf{1.3}\std{0.1} & \textbf{1.1}\std{0.1} & \textbf{0.8}\std{0.1} & 88.9\std{0.6} & 154 \\
\textbf{\ours (ours)} & CL & Reward & \textbf{0.942}\std{0.001} & 6.04\std{0.58} & 1.7\std{0.2} & 1.4\std{0.2} & 1.7\std{0.2} & \textbf{90.0}\std{0.6} & 192 \\
\bottomrule
\end{tabular}}}
\vspace{-1ex}
\caption{\textbf{Closed-loop driving results in Alpasim after post-training.}
The top block compares post-training methods on \aEdge and the bottom block on \tfFlow from the TransFuser family, each after gray reference policies (Appendix~\ref{sec:policy_details}).
States gives where the training data comes from, namely the recorded drive (GT), closed-loop rollouts guided toward it (Guided-CL), or free closed-loop rollouts (CL), and Target gives whether the training targets follow a reward or the recorded drive (GT).
Progress is route progress relative to the recorded drive, Corridor is the rate of exits from the 4\,m reference corridor, and GPU Hours is the post-training compute per run in H100 GPU-hours, with every run on eight nodes with eight GPUs each, except Flow-GRPO on \aEdge (five nodes) and SFT on \tfFlow (four GPUs).}
\label{tab:nominal}
\end{table*}

\subsection{Setup}
\label{sec:setup}

\paragraph{Policies.}
We investigate two main flow-based driving policies.
\tfFlow is a recent update to TransFuser~\cite{chitta2023transfuser,kesai2026py123dgarage}.
It has 68M parameters and takes two RGB frames from one front camera, at the current time and one second earlier, together with ego speed and three route points at 40, 60, and 80\,m.
It outputs 64 planar poses $(x,y,\psi)$ at 10\,Hz over 6.4\,s.
\aVLA is similar in architecture and size to Alpamayo 2 Edge~\cite{nvidia2026alpamayo2edge}. %
It has a 2.45B VLM backbone and a 0.2B action expert. It takes 22 RGB frames from six cameras over two seconds, 20 historical ego poses at 10\,Hz, and navigation text.
It outputs reasoning text and 64 future ego poses at 10\,Hz over 6.4\,s, obtained by integrating predicted acceleration and curvature through a dynamic bicycle model. The controller follows the output poses rather than directly executing the predicted controls.
Pretraining \aVLA with BC took about 9,500 H100 GPU-hours.

\paragraph{Data.}
We run all experiments in AlpaSim, which renders camera images of reconstructed scenes with the NuRec Gaussian-splatting renderer~\cite{nvidia2025nurec,wu20253dgut}.
We use 32,800 reconstructed driving scenes from proprietary and public \cite{nvidia2026alpasimchallenge} recordings. Their recorded scene intervals sum to 165.8\,h, with a median duration of 20\,s (Appendix~\ref{sec:training_data}).
For evaluation we use the Physical AI autonomous-vehicle dataset's~\cite{nvidia2025physicalai} validation set, which we refer to by PAI-875.
We exclude 38 of the 913 scenes because replaying their recorded trajectories produces off-road events in AlpaSim, leaving 875 evaluation scenes.
For stop-sign adaptation, we use a training set of 690 curated stop-sign scenes.
We evaluate on 28 scenes with sufficient ground-truth support, starting the policy one second before the recorded stop. We keep strict train-val split.

\paragraph{Metrics.}
We use the \challengeScore of the AlpaSim end-to-end closed-loop challenge~\cite{nvidia2026alpasimchallenge} as our main metric, as it jointly measures route progress and infraction-free driving.
The \challengeScore is zero for an at-fault collision, off-road event, or lateral exit from the 4\,m reference corridor. Otherwise, it is $\min(\max(p,0)/0.8,1)$, where $p$ is normalized progress along the recorded reference path.
Furthermore, we report km per infraction (km/Inf.), which divides the total distance driven by the number of rollouts with an at-fault collision or off-road event.
Corridor-only exits do not enter this denominator, so unlike the \challengeScore, km/Inf. ignores driving outside the reference corridor.
These two metrics are complemented by the percentage of rollouts with an at-fault collision or off-road event and progress.
For the stop-sign investigation, building on the stop and go metrics of Liang et al.~\cite{liang2026compactva}, we define a joint stop-and-go success rate.
A rollout succeeds only if it satisfies the required stop and hold, departs no later than one second after the recorded departure when departure is required, and has no counted incident over the full policy-controlled rollout.
If the recording remains stopped, continued holding replaces the departure requirement.
On stop-sign scenes, \ours checks each plan against this success criterion as an additional rule and repairs failing plans toward a timely stop, hold, and departure (Appendix~\ref{sec:reporting_details}).
Flow-GRPO uses the same success as a binary reward, and RoaD and \recovery train on these scenes with their usual targets.

\paragraph{Evaluation Protocol.}
Unless stated otherwise, we repeat each training with three independent seeds and select the best checkpoint for each seed by running one closed-loop rollout per PAI-875 scene at steps 100, 200, and 300 and selecting the checkpoint with the highest \challengeScore.
We evaluate the selected checkpoint with three rollouts per scene and report the mean and sample standard deviation across the three training seeds.
Selection and reporting use the same scenes, because a held-out split would hold too few infractions to measure. All methods use the same selection and evaluation protocol.
The public, base, and SFT policies have one checkpoint each, so their spread is instead the sample standard deviation across three evaluation repetitions.
Additional policy-gradient training details are provided in Appendix~\ref{sec:pg_details}.

\subsection{Results}
\label{sec:main_results}

\paragraph{Closed-loop post-training substantially improves already strong flow-matching policies.}
Table~\ref{tab:nominal} shows that the \aVLA base policy already outperforms both larger public models, and that closed-loop post-training improves it further.
Both RL with Flow-GRPO and closed-loop supervised fine-tuning raise the \challengeScore of both base policies, and the best methods increase km/Inf. by up to $2.6\times$ on \aVLA.
FPO++ is the exception and does not improve over the base policy.
Both RL baselines are single-turn (Appendix~\ref{sec:training_signals}). In preliminary experiments, multi-turn RL, which rewards the closed-loop drive, did not work well. For example, multi-turn Flow-GRPO reaches a \challengeScore of $0.894$ and $6.88$ km/Inf. on \aVLA, against $0.893$ and $6.64$ for the base policy.
The gains are not only due to further training or to adaptation to rendered images:
SFT on real images does not improve either policy, and SFT on re-rendered images performs much worse than \ours on both policies.
Moreover, \ours trained on states where the ego follows the recorded drive degrades the policy (Table~\ref{tab:ablations}), indicating that the improvement come from training on states visited in closed loop.

\paragraph{\ours outperforms prior post-training methods.}
\ours achieves the highest \challengeScore and route progress on both policies (Table~\ref{tab:nominal}), with the shortest post-training time among closed-loop methods on \aVLA.
Compared with Flow-GRPO, the strongest RL baseline, \ours improves both the \challengeScore and km/Inf. on both policies.
\recovery, which imitates the recorded drive, attains the highest km/Inf. and the lowest collision rate, while \ours trades part of this margin for progress, which the \challengeScore rewards.
On \tfFlow, this comes with a slightly higher collision rate than the base policy.

\begin{table}[t]
\centering
\setlength{\tabcolsep}{8pt}
\tablebox{\scalebox{0.8}{%
\begin{tabular}{lcc}
\toprule
Method & Stop-and-go\,\%$\uparrow$ & Nominal score$\uparrow$ \\
\midrule
\aEdge (base) & 14.3 & 0.893\std{0.002} \\
Flow-GRPO~\cite{liu2025flowgrpo} & 11.1\std{2.5} & 0.924\std{0.002} \\
RoaD~\cite{garciacobo2025road} & 15.1\std{3.0} & 0.898\std{0.008} \\
\textbf{\recovery (ours)} & 33.3\std{4.5} & 0.904\std{0.003} \\
\textbf{\ours (ours)} & \textbf{83.9}\std{1.8} & \textbf{0.944}\std{0.005} \\
\bottomrule
\end{tabular}}}
\vspace{-1ex}
\caption{\textbf{Stop-sign adaptation on \aVLA.}
Methods train jointly on nominal and stop-sign scenes at an $11{:}1$ ratio.
Stop success is the joint stop-and-go success from one second before the recorded stop (components in Appendix~\ref{sec:stop_components}).}
\label{tab:stop}
\end{table}

\begin{figure}[t]
  \centering
  \includegraphics[width=\linewidth]{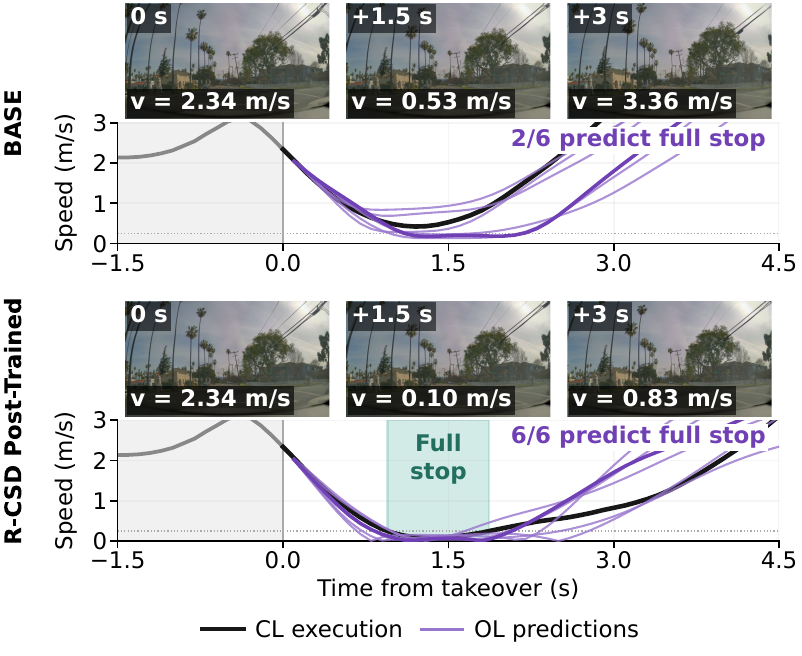}
  \caption{\textbf{Closed-loop post-training fixes a failure of open-loop imitation.}
    In a stop-sign scene, the \aVLA base policy predicts a full stop in only 2 of 6 plans and rolls through the stop.
    After \ours, all plans and the executed drive come to a full stop.}
  \label{fig:stop_example}
  \vspace{-0.4cm}
\end{figure}

\paragraph{\ours learns to comply with custom rewards, e.g. in stop sign scenarios.}
Table~\ref{tab:stop} evaluates stop-sign scenes, where the policy must come to a full stop, hold, and resume on time.
The base policy rarely completes this sequence, and neither Flow-GRPO nor RoaD improves stop sign compliance.
\recovery learns to stop but often fails to resume (Appendix~\ref{sec:stop_components}).
\ours raises stop-and-go success from $14.3\%$ to $83.9\%$ while also attaining the best nominal \challengeScore.
Figure~\ref{fig:stop_example} illustrates how closed-loop post-training corrects a failure case after open-loop BC.

\begin{table}[t]
\centering
\setlength{\tabcolsep}{4pt}
\tablebox{\resizebox{\columnwidth}{!}{%
\begin{tabular}{llcccc}
\toprule
Method & Data & Score$\uparrow$ & km/Inf.$\uparrow$ & Coll.\,\%$\downarrow$ & Off.\,\%$\downarrow$ \\
\midrule
RoaD~\cite{garciacobo2025road} & offline & 0.889\std{0.005} & 7.72\std{0.31} & 1.0\std{0.1} & 1.4\std{0.1} \\
 & online & \textbf{0.901}\std{0.008} & \textbf{11.15}\std{1.91} & \textbf{0.5}\std{0.1} & \textbf{1.2}\std{0.2} \\
\midrule
\recovery (ours) & offline & 0.681\std{0.033} & 2.42\std{0.35} & 3.0\std{1.5} & 3.6\std{0.6} \\
 & online & \textbf{0.914}\std{0.010} & \textbf{17.53}\std{5.46} & \textbf{0.3}\std{0.1} & \textbf{0.9}\std{0.4} \\
\midrule
\ours (ours) & offline & 0.932\std{0.004} & 13.98\std{3.44} & \textbf{0.5}\std{0.1} & 1.0\std{0.3} \\
 & online & \textbf{0.939}\std{0.003} & \textbf{16.96}\std{3.60} & 0.7\std{0.1} & \textbf{0.5}\std{0.1} \\
\bottomrule
\end{tabular}}}
\vspace{-1ex}
\caption{\textbf{Online versus offline data collection on \aVLA.}
Online rows, as in Table~\ref{tab:nominal}, collect rollouts with the policy being trained, and offline rows train on a fixed capture.}
\label{tab:freshness}
\end{table}

\paragraph{Fresh on-policy data improves closed-loop post-training.}
Table~\ref{tab:freshness} compares online collection with training on a fixed capture.
Online collection improves all three methods, but its importance depends on the targets.
RoaD gains modestly from online collection, consistent with~\cite{garciacobo2025road}, and \ours loses only little when trained offline: its \challengeScore drops from 0.939 to 0.932.
\recovery, in contrast, degrades well below the base policy when trained offline, suggesting that targets derived from the GT are more sensitive to stale data.

\begin{table}[t]
\centering
\setlength{\tabcolsep}{6pt}
\tablebox{\scalebox{0.8}{%
\begin{tabular}{lcc}
\toprule
Method & Score$\uparrow$ & km/Inf.$\uparrow$ \\
\midrule
\ours (ours) & 0.936\std{0.005} & \textbf{15.97}\std{3.01} \\
\ours w/o trajectory correction & 0.903\std{0.015} & 7.99\std{2.18} \\
\ours w/o peer retargeting & 0.929\std{0.004} & 12.76\std{1.77} \\
\ours w/o difficulty weighting & \textbf{0.938}\std{0.005} & 13.56\std{1.37} \\
\ours w/o closed-loop data & 0.752\std{0.016} & 3.62\std{0.32} \\
\ours w/ 5\% of the data & 0.916\std{0.003} & 9.38\std{0.62} \\
\ours w/ 25\% of the data & 0.934\std{0.004} & 14.53\std{2.54} \\
\ours w/ CAT-K ($K{=}8$) & 0.867\std{0.008} & 6.97\std{0.55} \\
\ours w/ CAT-K ($K{=}32$) & 0.859\std{0.002} & 7.76\std{1.58} \\
\midrule
\recovery (ours) & \textbf{0.914}\std{0.010} & \textbf{17.53}\std{5.46} \\
\recovery w/o CAT-K ($K{=}1$) & 0.760\std{0.057} & 2.37\std{0.59} \\
\bottomrule
\end{tabular}}}
\vspace{-1ex}
\caption{\textbf{Ablation study.}
Each variant removes or adds one component for the \aVLA policy. }
\label{tab:ablations}
\end{table}

\paragraph{Trajectory correction and closed-loop states are essential to \ours.}
Table~\ref{tab:ablations} ablates the components of \ours on \aVLA.
Removing trajectory correction causes the largest drop among the target-construction components, and removing peer retargeting a smaller one.
Removing the difficulty weighting leaves the \challengeScore unchanged and lowers km/Inf. slightly, which is within the seed spread.
Training on 25\% and 5\% of the data retains 95\% and about half of the \challengeScore gain, respectively.
Training on states where the ego follows the recorded drive degrades the policy below its base performance, and so does guiding the rollouts toward the recording with CAT-K, indicating that \ours benefits from the states its own policy visits.
\recovery, in contrast, relies on this guidance, and without CAT-K selection ($K{=}1$) its \challengeScore drops far below the base policy.

\begin{table}[t]
\centering
\setlength{\tabcolsep}{6pt}
\tablebox{\resizebox{\columnwidth}{!}{%
\begin{tabular}{llcc}
\toprule
Method & Training traffic & Score$\uparrow$ & km/Inf.$\uparrow$ \\
\midrule
\aEdge (base) & -- & 0.894\std{0.008} & 6.09\std{0.21} \\
\midrule
\recovery (ours) & Log-replay & 0.917\std{0.006} & 16.47\std{7.75} \\
\recovery (ours) & IDM & 0.914\std{0.004} & \textbf{17.51}\std{3.89} \\
\ours (ours) & Log-replay & \textbf{0.943}\std{0.003} & 14.66\std{2.41} \\
\ours (ours) & IDM & 0.938\std{0.007} & 15.82\std{6.49} \\
\bottomrule
\end{tabular}}}
\vspace{-1ex}
\caption{\textbf{Post-training with non-reactive traffic generalizes to reactive traffic.}
\aVLA policies post-trained with log-replay or IDM~\cite{treiber2000idm} traffic, all evaluated with IDM traffic.}
\label{tab:traffic}
\end{table}

\begin{table}[t]
\centering
\setlength{\tabcolsep}{4pt}
\tablebox{\resizebox{\columnwidth}{!}{%
\begin{tabular}{lcccc}
\toprule
 & \multicolumn{2}{c}{OmniDreams} & \multicolumn{2}{c}{NuRec} \\
\cmidrule(lr){2-3}\cmidrule(lr){4-5}
Method & Score$\uparrow$ & km/Inf.$\uparrow$ & Score$\uparrow$ & km/Inf.$\uparrow$ \\
\midrule
\tfFlow (base)~\cite{kesai2026py123dgarage} & 0.887 & 3.65 & 0.729 & 2.52 \\
SFT rendered images & 0.918 & 4.13 & 0.851 & \textbf{2.82} \\
\ours (ours) & \textbf{0.923} & \textbf{4.29} & \textbf{0.890} & 2.62 \\
\bottomrule
\end{tabular}}}
\vspace{-1ex}
\caption{\textbf{Training with a generative renderer.}
TransFuser policies post-trained on 1,080 public scenes rendered by OmniDreams~\cite{nvidia2026omnidreams}, a generative world model, and evaluated on 722 of the PAI-875 scenes with OmniDreams and with NuRec, the reconstruction renderer of all other experiments.
We only report TransFuser because OmniDreams supports only one camera, far from the six cameras that \aVLA consumes.
The setup differs from the other experiments in many further ways (Appendix~\ref{sec:generative_renderer}), so values are comparable only within a policy and renderer.}
\label{tab:omnidreams}
\end{table}

\paragraph{Post-training gains are robust to the traffic model and the renderer.}
All other experiments train and evaluate with non-reactive log-replay traffic.
When evaluated with reactive IDM traffic~\cite{treiber2000idm}, \recovery and \ours retain their gains, and training with IDM traffic brings no further improvement (Table~\ref{tab:traffic}).
Table~\ref{tab:omnidreams} replaces the reconstruction renderer with the generative OmniDreams world model~\cite{nvidia2026omnidreams} during training.
On \tfFlow, \ours attains the highest \challengeScore with both renderers, and its score gain transfers to NuRec.
Its km/Inf. under NuRec, however, stays below that of SFT on OmniDreams images.

\paragraph{Closed-loop training scales to large GPU clusters.}
Training throughput of \aVLA in \infra grows to 90\% of linear scaling from 8 to 64 nodes, where it renders at least 8,070 camera images per second at 81\% mean GPU utilization (Appendix~\ref{sec:infra}).
Appendix~\ref{sec:world_engine} compares \infra with World Engine~\cite{li2026worldengine} on a VADv2 recipe.

\section{Conclusion}
\label{sec:conclusion}

We built \infra, a scalable closed-loop training infrastructure for end-to-end AV policies, and on top of it propose \ours, which builds supervised targets by correcting and retargeting the policy's own plans, without action likelihoods.
On \aVLA and TransFuser, closed-loop post-training gives large gains, and our ablations show the importance of closed-loop data, online training, and correction targets.

\paragraph{Limitations.}
We train and evaluate all policies in simulation.
The transfer between simulators is encouraging, but future work should evaluate and address the sim-to-real gap explicitly.
We also rely on a small set of rule-based metrics. Closed-loop simulation and RL need more comprehensive metrics. All of our
proposed methods work in the single-turn setting, detached from neighboring inference steps.
We leave multi-turn closed-loop training to future work.

{
    \small
    \bibliographystyle{ieeenat_fullname}
    \bibliography{main}
}

\clearpage
\onecolumn
\appendix
\section{Experimental details}
\label{sec:details}
\comment{This section collects details that we will later integrate into the main text.}

\subsection{Training data and initial policy difficulty}
\label{sec:training_data}
\begin{table}[H]
\centering
\small
\setlength{\tabcolsep}{6pt}
\tablebox{%
\begin{tabular}{lrrrrr}
\toprule
Source pool & Scenes & Recorded hours & Duration median [Q1, Q3] (s) & Coll.\ or off-road (\%) & Corridor exit (\%) \\
\midrule
Proprietary A & 11,774 & 41.86 & 10 [10, 10] & 1.7 & 4.6 \\
Proprietary B & 18,045 & 100.24 & 20 [20, 20] & 11.2 & 10.6 \\
Public & 1,080 & 6.00 & 20 [20, 20] & 8.7 & 9.4 \\
Proprietary C & 1,901 & 17.66 & 35 [35, 35] & 7.1 & 13.0 \\
\midrule
Total & 32,800 & 165.76 & 20 [10, 20] & 6.9 & 8.2 \\
\bottomrule
\end{tabular}}
\caption{Training-pool composition, recorded scene duration, and initial \aVLA difficulty.}
\label{tab:training_data}
\end{table}

Table~\ref{tab:training_data} lists the four pools of training scenes.
The three proprietary pools come from different internal data sources that were built for different purposes, which is why they differ in size and scene duration, and we keep them separate.

Training draws a scene in two stages.
The first stage selects a pool: proprietary A, proprietary B, public, and proprietary C have shares of 25\%, 30\%, 25\%, and 20\%, respectively.
We set these shares heuristically and did not ablate them.
The second stage selects a scene inside the pool.
\ours and the policy-gradient baselines learn only from plan groups that mix good and bad plans, and many ticks have no such group.
They therefore use \emph{difficulty weighting}: they draw a scene with a probability proportional to $1+(\omega-1)(m+\kappa f)$, which upweights the scenes whose plan groups carry a training signal.
\recovery and RoaD obtain a target at every tick, so they do not need the weighting and draw the scene uniformly.
Here $m$ is the share of the plans of a tick that are bad and have a target, and $f$ is the share of ticks whose bad plans have no target.
Both are running averages over the draws of the scene, and a run of the base policy initializes them.

\subsection{Training, evaluation, and reporting}
\label{sec:policy_details}
\label{sec:reporting_details}
This section gives additional details behind the result tables of \cref{sec:experiments}.
\begin{itemize}
\item Alpamayo 1.5-10B in Table~\ref{tab:nominal} is evaluated with four cameras and with the map route converted to navigation text by the public helper.
When the initial or runtime waypoint sanity check fails, it falls back to driving without navigation text.
\item TF-LTFv6 in Table~\ref{tab:nominal} is the public TransFuser LTFv6 checkpoint used by default in AlpaSim, run with route input.
It is the older and weaker TransFuser reference: it has no flow head and samples its six trajectories with decoder dropout.
\tfFlow, the newer TransFuser that we post-train, samples them with flow matching.
\item The public, base and SFT policies in Table~\ref{tab:nominal} use a single training seed, and we report their final checkpoint without closed-loop checkpoint selection. The standard deviation of their evaluation is the sample standard deviation across three evaluation repeats on the 875 scenes.
\item The GPU hour difference between SFT with GT and rendered images in Table~\ref{tab:nominal} is due to data-loading time: rendered images are cached, resulting in faster loading.
\item \ours w/o closed-loop data in Table~\ref{tab:ablations} trains on states where the ego follows the recorded drive.
\item The \ours (ours) row in Table~\ref{tab:ablations} comes from a different training run than the \ours row in Table~\ref{tab:nominal}.
\item \ours w/ 5\% and w/ 25\% of the data in Table~\ref{tab:ablations} train on a fixed fraction of the scenes of each training suite, with the step budget scaled by the same fraction.
Checkpoint selection therefore uses steps 5, 10, and 15 for 5\% and steps 25, 50, and 75 for 25\%.
\item On stop-sign scenes, the stop rule of \ours applies the stop-and-go criterion of the evaluation to each plan, appended to the already driven part of the rollout.
A plan must stop near the recorded stop position and hold until the recorded departure, within a tolerance.
A stop counts when the ego stays below 0.25\,m/s for at least 0.5\,s within 2\,m of the recorded stop position.
Once the departure deadline falls within the plan horizon, the plan must also depart no later than one second after the recorded departure.
The corrector repairs a failing plan toward these stop, hold, and departure goals, while the nominal rules still apply.
Training mixes nominal and stop-sign scenes at an 11:1 ratio.
\item SFT trains on the recorded drives of the scenes that one \ours run visited during training, with the recorded camera images or with NuRec renderings of the same clips.
For \aVLA, it trains only the action expert on about 8,700 clips (208k samples) for about 710 steps, with learning rate $10^{-5}$ and batch size 576.
For \tfFlow, it trains on about 8,400 clips (92k samples) for 400 steps, with batch size 512 and learning rates $10^{-6}$ for the backbone and $4\cdot10^{-5}$ for the planner.
\item The offline rows of Table~\ref{tab:freshness} collect the rollouts and their targets once with the base policy.
Training then draws from this fixed capture for 300 steps, with as many samples per step as the online run.
The capture holds 810,149 samples for \recovery and 396,322 for \ours.
\item With IDM traffic in Table~\ref{tab:traffic}, the cars, trucks, and cyclists keep their recorded paths and an IDM sets their speed, with maximum acceleration 1.5\,m/s$^2$, comfortable deceleration 2.0\,m/s$^2$, time headway 1.5\,s, and minimum gap 2\,m.
All other objects replay the recording.
When \ours trains with IDM traffic, the checker and the corrector use the futures of the other agents from the rollout instead of the recording.
\item The BC pretraining of \aVLA took about 9,500 H100 GPU-hours.
\ours adds 243 GPU-hours (Table~\ref{tab:nominal}), which is 2.6\% of it.
\end{itemize}

\subsection{Policy-gradient baselines}
\label{sec:pg_details}
This subsection details the policy-gradient baselines, Flow-GRPO and FPO++, and the sampling and training setup that all methods share.
\aVLA replans every $0.1$\,s (10\,Hz), while TransFuser replans every
$0.5$\,s (2\,Hz), and each replan is a \emph{tick}. For all post-training methods, plan groups are formed at every second \aVLA tick
($0.2$\,s) and at every TransFuser tick ($0.5$\,s); intervening
\aVLA ticks sample one plan.

\paragraph{Reward.}
Both baselines are single-turn (\cref{sec:training_signals}).
Each plan of a group is scored as a forecast over its 6.4\,s horizon against the recorded futures of the other agents, and one uniformly drawn plan continues the drive.
The reward of FPO++ follows the \challengeScore: it is zero if the forecast has an at-fault collision, an off-road event, or a corridor exit, and otherwise $\min(p/0.8,1)$, where $p\in[0,1]$ is the progress of the plan relative to the recording.
Flow-GRPO uses a binary reward: it is 1 if the checker of \ours (\cref{sec:csd}) classifies the forecast as good, and 0 otherwise.

\paragraph{Multi-turn Flow-GRPO.}
The multi-turn variant of \cref{sec:main_results} forms groups of 16 closed-loop rollouts of the same scene and rewards each rollout with its \challengeScore.
It trains for one pass over the rollouts of each training step, learning rate $10^{-6}$, ratio clip $10^{-4}$, and KL weight 0.04, with three training seeds and the checkpoint selection of the other methods.

\paragraph{Choice of hyperparameters.}
\cref{tab:training_hyperparameters} lists the training hyperparameters of all methods on \aVLA.
All methods collect 48 rollouts of 19.9\,s per training step, train on 24 GPUs, and decay the learning rate with a cosine schedule.
Each training step trains only on its own fresh rollouts.
For \ours, we chose ten passes per training step so that the training GPUs are busy for most of a training step.
\recovery and RoaD obtain about twice as many training rows from a rollout, so six passes give about the same number of gradient updates per training step.
Flow-GRPO keeps the values of \ours for the number of plans, the passes, the learning rate, and the batch size, so that it differs from \ours in the objective and the sampler but not in the training budget.
FPO++ uses one pass and a lower learning rate: with ten passes and the learning rate of \ours, its plans lost their diversity early in training and the reward did not improve.
FPO++ also disables the asymmetric trust region per recommendation from \cite{yi2026fpopp} on finetuning. 
On \tfFlow, all methods use the values of \cref{tab:training_hyperparameters} with about 152 rollouts per training step, and Flow-GRPO uses an SDE noise coefficient of 0.7.

\begin{table}[H]
\centering
\setlength{\tabcolsep}{6pt}
\tablebox{\scalebox{0.8}{%
\begin{tabular}{lccccc}
\toprule
 & \ours & \recovery & RoaD & Flow-GRPO & FPO++ \\
\midrule
Plans per tick & 8 & 32 & 32 & 8 & 16 \\
Passes per training step & 10 & 6 & 6 & 10 & 1 \\
Learning rate & $3\cdot10^{-5}$ & $3\cdot10^{-5}$ & $3\cdot10^{-5}$ & $3\cdot10^{-5}$ & $10^{-6}$ \\
Warm-up steps & 15 & 15 & 15 & 15 & 20 \\
Training steps & 300 & 300 & 300 & 300 & 300 \\
Batch size & 576 & 576 & 576 & 576 & 384 \\
Sampler & ODE & ODE & ODE & SDE & SDE \\
Source noise scale & 1.3 & 1.3 & 1.3 & 1.0 & 1.0 \\
SDE noise coefficient & -- & -- & -- & 0.2 & 0.2 \\
Ratio clip & -- & -- & -- & $10^{-4}$ & 0.2 \\
KL weight & -- & -- & -- & 0 & 0 \\
Monte Carlo draws & -- & -- & -- & -- & 4 \\
\bottomrule
\end{tabular}}}
\vspace{-1ex}
\caption{\textbf{Training hyperparameters on \aVLA.} The values for \tfFlow are given in the text.}
\label{tab:training_hyperparameters}
\end{table}

\subsection{Rollouts and training signals}
\label{sec:training_signals}
\label{sec:recovery_details}
\begin{figure}[H]
  \centering
  \includegraphics[width=0.8\linewidth]{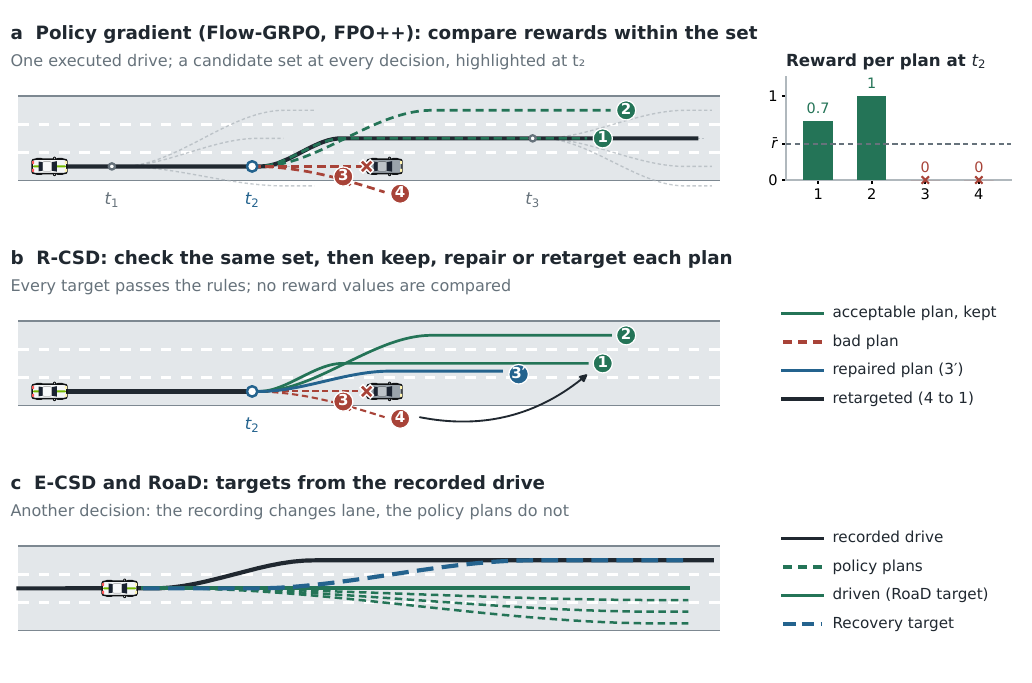}
  \caption{\textbf{Training signals at a visited state.}
    (a) The policy-gradient baselines compare the rewards of the plans with the mean of the group (dashed).
    (b) \ours keeps the acceptable plans 1 and 2, repairs the colliding plan 3 into $3'$, and retargets plan 4, which leaves the road, to plan 1.
    (c) The recorded drive changes lane, and the policy plans do not. \recovery and RoaD execute the plan closest to the recording, which stays in the lane. The \recovery target starts on this plan and rejoins the recording. The RoaD target is the driven continuation, here the executed plan.
    Geometry and rewards are illustrative.}
  \label{fig:grouping}
\end{figure}

All post-training methods of this paper share three building blocks, which Figure~\ref{fig:grouping} shows on one scene.
\begin{itemize}
\item \emph{Ticks.} The policy drives the scene in closed loop and replans at fixed intervals. Each replan at a visited state is a tick ($t_1$, $t_2$, $t_3$ in the figure).
\item \emph{Plan groups.} At a tick, the policy samples $K$ plans from $K$ source noises.
\item \emph{Execution.} One plan continues the drive, and the next tick starts from the state that it reaches.
\end{itemize}
The methods differ in the plan that they execute and in the training signal that they derive from the plan group.
\begin{itemize}
\item \emph{Policy gradient} (Figure~\ref{fig:grouping}a). Flow-GRPO and FPO++ score each plan as a forecast against the recorded futures of the other agents (\cref{sec:pg_details}). The reward of a plan relative to the mean of its group decides whether its likelihood rises or falls. One uniformly drawn plan is executed.
\item \emph{Sampling for FPO} FPO's objective is sampler-agnostic: it scores path endpoints with the flow-matching loss and needs no transition densities. The original FPO paper samples the ODE; our FPO++ rows keep the same SDE sampler as Flow-GRPO (Table 8) so that the two methods differ only in the objective.
\item \emph{\ours} (Figure~\ref{fig:grouping}b). \ours checks the same group against the rules derived from the reward (\cref{sec:csd}). An acceptable plan is its own target. A bad plan takes its repaired version as target, or the target of an acceptable plan if the repair fails. The update is supervised, and one uniformly drawn plan is executed.
\item \emph{\recovery and RoaD} (Figure~\ref{fig:grouping}c). Both execute the plan closest to the recorded drive and do not use the other plans. The distance is the mean distance between the four corners of the ego bounding box at the plan and at the recorded poses, over the first $N_c$ waypoints. If any of these waypoints is more than $\delta$ from the recording, the car drives the recovery trajectory of Eq.~\ref{eq:blend} instead of the plan. \recovery fits a target that blends the executed plan onto the recording (\cref{sec:recovery}). RoaD fits the trajectory that the car drives after the tick. Rollouts with a collision, or with a driven deviation of at least 3\,m from the recording, yield no targets.
\end{itemize}
The signals of the policy-gradient baselines, of \ours, and of \recovery depend only on the plan group of a tick and on the recording, so they are single-turn.
The RoaD target depends on the later ticks of the same rollout, so it is multi-turn.

\subsection{Hyperparameters}
\label{sec:hyperparameters}
\cref{tab:hyperparameters} lists the values of the hyperparameters of \cref{sec:method} and of this appendix.
\begin{table}[t]
\centering
\setlength{\tabcolsep}{6pt}
\tablebox{\scalebox{0.8}{%
\begin{tabular}{llc}
\toprule
Symbol & Meaning & Value \\
\midrule
\multicolumn{3}{l}{\emph{Both methods}} \\
$\eta$ & Source noise scale & 1.3 \\
$H$ & Plan waypoints & 64 \\
$\Delta t$ & Waypoint spacing & 0.1\,s \\
\midrule
\multicolumn{3}{l}{\emph{\recovery}} \\
$K_{\text{\recovery}}$ & Plans per tick & 32 \\
$E_{\text{\recovery}}$ & Passes per training step & 6 \\
$N_b$ & Blend waypoints & first 3\,s \\
$N_c$ & Selection waypoints & first 2\,s \\
$\delta$ & Recovery threshold & 3\,m \\
\midrule
\multicolumn{3}{l}{\emph{\ours: rollouts and update}} \\
$K_{\text{\ours}}$ & Plans per tick & 8 \\
$E_{\text{\ours}}$ & Passes per training step & 10 \\
$\alpha$ & Weight of good plans & 0.25 \\
\midrule
\multicolumn{3}{l}{\emph{\ours: checking}} \\
$w$ & Corridor half-width & 4\,m \\
$\gamma$ & Required progress fraction & 0.7 \\
$\gamma^\star$ & Progress margin target & 0.9 \\
$\mu$ & Clearance margin & 0.5\,m \\
$T_r$ & Margin ramp time & 1\,s \\
\midrule
\multicolumn{3}{l}{\emph{\ours: difficulty weighting}} \\
$\omega$ & Maximum weight ratio & 10 \\
$\kappa$ & Weight of ticks without a target & 0.5 \\
\midrule
\multicolumn{3}{l}{\emph{\ours: correction}} \\
$n_c$ & Control points & 6 \\
$S$ & Adam steps & 120 \\
$\lambda_m$ & Margin claim weight & 10 \\
$\lambda_\delta$ & Lateral deviation weight & 0.1 \\
$\lambda_u,\lambda_s$ & Control change and smoothness weights & 0.3 \\
$\lambda_v$ & Reversing weight & 10 \\
$\underline{v}$ & Minimum speed & 0.1\,m/s \\
\bottomrule
\end{tabular}}}
\vspace{-1ex}
\caption{\textbf{Hyperparameters of \recovery and \ours.}}
\label{tab:hyperparameters}
\end{table}

\subsection{Corrector details}
\label{sec:corrector_details}
\paragraph{Slacks and margins.}
The progress slack is $\sigma^{\text{prog}}(a)=p(a)-\gamma\,p_h$, where $p$ and $p_h$ are the progress
of the plan and of the recorded human along the recorded path over the window.
A plan also passes the progress rule when it and the recording both move less than 3\,m.
The \challengeScore gives full progress credit at a fraction of 0.8 of the recorded progress.
The required fraction $\gamma$ lies below it and the target $\gamma^\star$ above it, so a corrected plan aims for full credit.
The margins are
$m^\star=(m^\star_{\text{act}},m^\star_{\text{road}},m^\star_{\text{cor}},m^\star_{\text{prog}})
=(\mu,\mu,\mu,(\gamma^\star-\gamma)\,p_h)$, with clearance margin $\mu$ and progress target $\gamma^\star$.
The checker sends an acceptable plan to the corrector only if its road, corridor, or progress slack falls below the margin.
Ticks with less than 4\,s of recorded future are discarded.

\paragraph{Objective.}
The corrector optimizes a refined form of Eq.~\ref{eq:correction}.
It adds claimed margins $m\in\mathbb{R}^4$ as variables:
\begin{equation}
  \begin{aligned}
  \mathcal{J}(c,m)={}&\textstyle\sum_{j}\sum_{t}
      \big[r_t m_j-\sigma^j_t(\tilde a^k)\big]_+
      +\big[m_{\text{prog}}-\sigma^{\text{prog}}(\tilde a^k)\big]_+\\
    &+\lambda_m\big\|[m^\star-m]_+\big\|_1+\mathcal{R}(c,\tilde a^k).
  \end{aligned}
  \label{eq:correction_full}
\end{equation}
The third term pulls each claim $m_j$ up to the margin $m^\star_j$ of its rule, so a margin that the scene cannot provide lowers only its own claim.
The factor $r_t=\min(t\,\Delta t/T_r,1)$ ramps the margin in over the time $T_r$, with waypoint spacing $\Delta t$.

\paragraph{Procedure.}
The corrector runs up to $S$ Adam steps with learning rate 0.05.
It stops early once an iterate satisfies all rules and the best loss has improved by less than 5\% over 10 steps, and it returns the iterate with the lowest loss among those that satisfy the rules.
The simulator's scorer then checks the result exactly.
If it rejects the plan, the agents that the plan hits are added to the objective and the optimization runs again, for up to three rounds per plan.
An accepted plan is mapped back to the action space of the policy.

\subsection{Generative renderer experiments}
\label{sec:generative_renderer}
The OmniDreams experiment in Table~\ref{tab:omnidreams} differs from the other experiments in the following ways, to account for the limitations and additional requirements of the OmniDreams renderer.
\begin{itemize}
\item OmniDreams uses 267\,ms ticks, 533\,ms planning interval, and 1.07\,s of history. NuRec evaluation uses 100\,ms ticks, 500\,ms planning interval, and 1\,s of history.
\item Neither renderer in this experiment injects the hood images or navigation inputs of the other experiments. Both renderers exclude actors that the renderer marks as static. The actors that are not rendered are excluded from collision checks.  %
\item Post-training uses only the 1,080 scenes of the public scene suit in Table~\ref{tab:training_data}, instead of all four scene suits.
Evaluation uses 722 of the PAI-875 scenes, namely those with usable public video inputs required for OmniDreams.
The training and evaluation scenes share no clips.
\item All entries are point estimates from a single training seed. %
\item SFT rendered images supervises the recorded trajectory on OmniDreams renderings of states where the ego follows the recorded drive.
\end{itemize}

\section{Additional results}
\label{sec:additional_results}

\subsection{Stop-sign adaptation}
\label{sec:stop_components}
\begin{table}[H]
\centering
\setlength{\tabcolsep}{8pt}
\tablebox{\scalebox{0.8}{%
\begin{tabular}{lcccccc}
\toprule
 & \multicolumn{5}{c}{Stop-sign scenes, starts at $T{-}1$\,s (\%)} & Nominal driving \\
\cmidrule(lr){2-6}\cmidrule(lr){7-7}
Method & Success$\uparrow$ & Stop$\uparrow$ & Hold$\uparrow$ & Resume$\uparrow$ & Incident-free$\uparrow$ & Score$\uparrow$ \\
\midrule
\aEdge (base) & 14.3 & 17.9 & 14.3 & 14.8 & 96.4 & 0.893\std{0.002} \\
\midrule
Flow-GRPO~\cite{liu2025flowgrpo} & 11.1\std{2.5} & 16.7\std{2.1} & 12.7\std{1.8} & 12.8\std{2.6} & 96.0\std{1.8} & 0.924\std{0.002} \\
RoaD~\cite{garciacobo2025road} & 15.1\std{3.0} & 23.4\std{1.8} & 23.4\std{1.8} & 11.9\std{3.1} & 95.2\std{2.1} & 0.898\std{0.008} \\
\textbf{\recovery (ours)} & 33.3\std{4.5} & \textbf{95.2}\std{3.7} & \textbf{95.2}\std{3.7} & 30.9\std{4.7} & 91.7\std{1.0} & 0.904\std{0.003} \\
\textbf{\ours (ours)} & \textbf{83.9}\std{1.8} & 91.7\std{2.1} & 88.1\std{2.1} & \textbf{87.7}\std{1.1} & \textbf{100.0}\std{0.0} & \textbf{0.944}\std{0.005} \\
\bottomrule
\end{tabular}}}
\vspace{-1ex}
\caption{\textbf{Stop-sign submetrics on \aVLA.}
Components of the stop-and-go success of Table~\ref{tab:stop}.
A start succeeds only if it stops, holds, resumes on time, and is incident-free.
Resume counts only starts where the recording departs, so Success can exceed Resume.}
\label{tab:stop_submetrics}
\end{table}

Table~\ref{tab:stop_submetrics} decomposes the stop-and-go success of Table~\ref{tab:stop}.
\recovery stops and holds in 95.2\% of the starts but resumes on time in only 30.9\%, so its success stays at 33.3\%. \ours resumes in 87.7\%.
Of 30 stop-sign evaluation scenes, we use the 28 whose recording covers the full assessment window. Each training seed is evaluated on them with three rollouts each, which gives 84 outcomes.

\subsection{\recovery ablations}
\label{sec:recovery_target_shape}
\begin{table}[H]
\centering
\setlength{\tabcolsep}{4pt}
\tablebox{\scalebox{0.8}{%
\begin{tabular}{llcccc}
\toprule
Variant & Blend & $K$ & Score$\uparrow$ & km/Inf.$\uparrow$ & Failed\% \\
\midrule
\textbf{\recovery (ours)} & cubic & 32 & \textbf{0.914}\std{0.010} & \textbf{17.53}\std{5.46} & 4.7 \\
\recovery w/ linear blend & linear & 32 & 0.908\std{0.013} & 15.36\std{5.69} & 4.9 \\
\recovery w/ line to the recording & cubic & 32 & 0.748\std{0.005} & 1.35\std{0.01} & 21.7 \\
\recovery w/ constant velocity & cubic & 32 & 0.452\std{0.003} & 0.59\std{0.01} & 45.8 \\
\recovery w/o CAT-K & cubic & 1 & 0.760\std{0.057} & 2.37\std{0.59} & 18 \\
\bottomrule
\end{tabular}}}
\vspace{-1ex}
\caption{\textbf{Ablations of the \recovery target and rollouts on \aVLA.}
The $K{=}1$ row is the \recovery w/o CAT-K run of Table~\ref{tab:ablations}.}
\label{tab:recovery_target_shape}
\end{table}
Here we ablate design choices of \recovery: the base plan of its blend into the expert trajectory, how it blends into it, and the CAT-K selection during rollouts.
Recall that, for each waypoint $t$, our target blends the policy plan $a_t$ that the car executed onto the expert recording $h_t$ (Eqs.~\ref{eq:blend} and~\ref{eq:smoothstep}):
\begin{equation*}
  \bar a_t=(1-\beta_t)\,a_t+\beta_t\,h_t,\qquad
  \beta_t=3s_t^2-2s_t^3,\qquad
  s_t=\min\big((t-1)/(N_b-1),1\big),
\end{equation*}
where $\beta_t$ is the blending coefficient and $N_b$ is the number of blend waypoints.
A more common, naive target ignores the policy plan and only steers the car back to the recording.
Table~\ref{tab:recovery_target_shape} compares \recovery with the following variants, each of which changes one part and keeps all other settings:
\begin{itemize}
\item \emph{Line to the recording} replaces $a_t$ by a straight line from the current position to the recorded pose at the end of the blend, $\ell_t=(t/N_b)\,h_{N_b}$ for $t\le N_b$, driven at constant speed.
\item \emph{Constant velocity} replaces $a_t$ by a straight line along the current heading, driven at the speed of the last 0.1\,s.
\item \emph{Linear blend} replaces the cubic blending coefficient of Eq.~\ref{eq:smoothstep} by $\beta_t=s_t$.
\item \emph{Without CAT-K} ($K{=}1$) samples a single plan per tick, so the rollout no longer selects the plan closest to the recording.
\end{itemize}
Training and evaluation follow \cref{sec:setup}.
Both naive targets end well below the base policy (Table~\ref{tab:nominal}).
With the line to the recording, most failed rollouts leave the road or the corridor.
This fits a straight line that cuts corners in curves, despite the blend towards the expert recording.
Constant velocity has the lowest score of all variants and, unlike the line to the recording, also leads to many at-fault collisions.
Starting from the policy plan changes the plan only as much as needed to return to the recording, which makes this start essential.

Without CAT-K selection, the policy also ends well below the base policy, about as low as with the line to the recording.
As argued for CAT-K~\cite{zhang2025catk}, the rollouts can then drift far from the recording, for example by going straight where the recording turns.
The recording is then no longer a valid target, and blending onto it pulls the policy towards a drive that does not fit the visited state.

The shape of the blend matters less.
The cubic blend gives a slightly higher mean score and more kilometers per infraction than the linear blend, but the difference is within the seed spread and not statistically significant.

\section{Closed-loop training infrastructure}
\label{sec:infra}

\subsection{\infra}
\label{sec:anonymgym}

\begin{figure*}[t]
  \centering
  \includegraphics[height=0.258\textwidth]{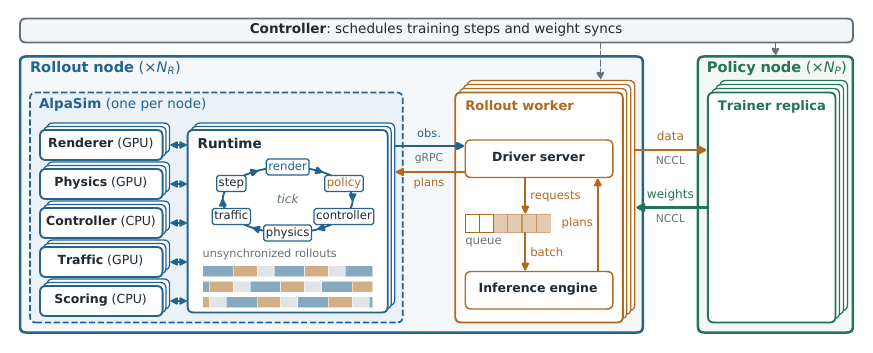}\hfill
  \includegraphics[height=0.258\textwidth]{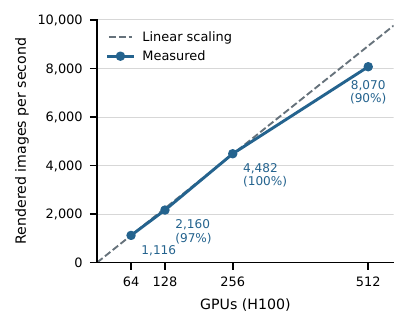}
  \caption{\textbf{\infra architecture and scaling.} \textbf{Left:} Stacked boxes denote parallel
    processes or replicas. The bars in the runtime show three concurrent rollouts over time, each
    alternating between rendering, policy inference, and the remaining simulation
    steps (gray). Because the rollouts are not synchronized, renderers and inference engines work at
    the same time. Policy requests wait in a queue, and the inference engine batches whatever requests
    are waiting. \textbf{Right:} Training throughput of the \aVLA policy
    on 8 to 64 nodes of eight H100 GPUs, with six rendered 1080p images per trained policy step.
    Labels give the fraction of linear scaling (dashed).}
  \label{fig:infra}
\end{figure*}

To train AV policies in closed loop, we build \infra, a scalable, model-agnostic infrastructure that
connects the AlpaSim simulator, policy inference workers, and training workers. Each training
iteration of a camera-based driving policy couples three workloads. The simulator renders camera
frames from the current ego pose and advances dynamics, controller, and traffic. Policy inference
runs forward passes of the driving policy. The trainer updates the policy weights on completed
rollouts and sends the new weights back to the inference workers.
All three workloads need large amounts of GPU compute and memory. A naive implementation runs them
in sequence. If each workload has its own GPUs, those GPUs sit idle while the other workloads run.
If the workloads share GPUs, time is lost moving weights, rollout data, and 3DGS scene artifacts in
and out of GPU memory. \infra therefore distributes the three workloads across nodes, runs them
concurrently and asynchronously, and balances their throughputs to keep all GPUs busy
(\cref{fig:infra}, left).

\paragraph{Architecture.}
\infra uses two node types: rollout nodes and policy nodes. Each rollout node runs one
AlpaSim~\cite{nvidia2025alpasim} deployment and several rollout workers for policy inference. The
AlpaSim runtime runs many rollouts concurrently (128 in our experiments) and calls the renderers,
physics, and vehicle controllers at every simulation tick. Other agents replay their recorded
trajectories or, optionally, follow a traffic model. The runtime does not synchronize the ticks of
concurrent rollouts, so simulation and inference run at the same time. For each policy decision,
the runtime sends the rendered frames and the ego state to a rollout worker over gRPC, where the
request enters a queue. The worker's inference engine runs continuously and builds each batch from
the requests that are in the queue at that moment. Finished rollouts stay in host memory until the
trainers pull them over NCCL. Policy nodes run one trainer replica per GPU, although very large
policies can use multi-GPU replicas. After each trainer step, the trainers broadcast the new
weights to all rollout workers. The workers receive the weights in a background process and apply
them between two policy decisions. Because a rollout can last from tens of seconds to minutes,
depending on its length and control frequency, this also happens in the middle of an episode. The
Cosmos RL~\cite{nvidia2025cosmosrl} controller orchestrates the rollout and policy nodes and
schedules the data and weight transfers.

On top of AlpaSim and Cosmos RL, \infra adds (i) support for driving policies and their data
formats, (ii) batched inference across concurrent rollouts, (iii) weight synchronization in the
background, with weight updates in the middle of an episode, (iv) policy adapters for RL training
of driving planners, (v) an NCCL transport for multi-camera episodes, and (vi) driving-specific
training components, such as rewards and training targets derived from AlpaSim's metrics. Further
engineering work covers the recovery from failed AlpaSim rollouts and scenes, the launch of
multi-node runs, telemetry, and many smaller optimizations that increase throughput.

\paragraph{Throughput and scaling.}
We measure throughput during \aVLA training with Flow-GRPO on nodes with eight H100 GPUs each.
The measurement window excludes startup time. \Cref{fig:infra} (right) shows the throughput from 8 to 64 nodes (64 to 512 GPUs). We simulate
six rendered camera images at 1080p for each policy step. Frames of steps that do
not enter training are not counted, so this is a lower bound on the rendering rate.\footnote{Only about 145 of 199 simulated steps per rollout enter training; the rest are warm-up
context frames or leave the 4\,m corridor around the recorded path. The true rate is about
1.4$\times$ higher.} From 8 to 64
nodes, the number of trained policy steps per second grows 7.2-fold, from 186 to 1,345, which is
90\% of linear scaling. At 64 nodes, \infra renders at least 8,070 camera images per second at
1080p. Across all scales, the mean GPU utilization reported by \texttt{nvidia-smi} is 81\%
(79--84\%), which is high given the diversity of workloads.

\clearpage %
\subsection{World Engine comparison}
\label{sec:world_engine}

We compare \infra{} with World Engine~\cite{li2026worldengine} on VADv2~\cite{jiang2024vadv2}. 
We integrated the World Engine model, input pipeline, and losses into \infra{} and reproduced the rare-log recipe, which trains on selected rare and normal examples from recorded logs without anchor mining.
With matched initialization, data order, optimizer, schedule, and evaluation, the epoch-8 checkpoints differ by 1.1 PDMS points and 0.003 in AlpaSim score (Table~\ref{tab:world_reproduction}).

Table~\ref{tab:world_refresh} reports AlpaSim scores for checkpoints trained
with mined anchors. We evaluated the released World Engine checkpoint in
AlpaSim and obtained a score of 0.486. For \infra{}, we report the checkpoint
with the highest evaluation score during training: at epoch~4, \infra{} scored
0.498 with fixed anchors and 0.513 with anchors refreshed during training.
Each \infra{} row is a single run.

With matched GPU and CPU counts, \infra{} is $1.24\times$ faster
for prepared-data training and $1.82\times$ faster for anchor mining
(Table~\ref{tab:world_speed}). Both workloads retain the main computation
of the World Engine recipe: VADv2 training in the former and scoring
8,192 plans per tick in the latter.

On its intended workload of online \aVLA{} post-training, \infra{} processes
186 planning ticks per second (Table~\ref{tab:world_throughput}).
This corresponds to 2.9 planning ticks per second per GPU across all 64 GPUs, or
4.7 when counting only the 40 rollout GPUs. These rates are about
$41\times$ and $67\times$ the World Engine anchor-mining rate, respectively. Unlike the
matched timings in Table~\ref{tab:world_speed}, these rates compare
deployments with different policies, scene data, renderers, and scoring workloads.

\begin{table*}[!htbp]
\centering\small
\setlength{\tabcolsep}{4pt}
\tablebox{%
\begin{tabular}{llcc}
\toprule
Policy & Training framework & PDMS$\uparrow$ & AlpaSim score$\uparrow$ \\
\midrule
VADv2 & World Engine & $63.663$ & $0.455$ \\
VADv2 & \infra & $62.535$ & $0.452$ \\
\bottomrule
\end{tabular}}
\caption{\textbf{World Engine recipe reproduction.} VADv2~\cite{jiang2024vadv2} with matched initialization, data order, and rare-log recipe at epoch 8.}
\label{tab:world_reproduction}
\end{table*}

\begin{table*}[!htbp]
\centering\small
\setlength{\tabcolsep}{4pt}
\tablebox{%
\begin{tabular}{llcc}
\toprule
Framework & Anchor mining & Epoch & AlpaSim score$\uparrow$ \\
\midrule
World Engine & Once before training & -- & $0.486$ \\
\infra & Once before training & 4 & $0.498$ \\
\infra & Refreshed during training & 4 & $0.513$ \\
\bottomrule
\end{tabular}}
\caption{\textbf{VADv2 trained with mined anchors.} The World Engine row is the
released checkpoint evaluated in AlpaSim; \infra rows report the best
evaluation score during a single training run.}
\label{tab:world_refresh}
\end{table*}

\begin{table*}[!htbp]
\centering\small
\setlength{\tabcolsep}{4pt}
\tablebox{%
\begin{tabular}{llccc}
\toprule
Workload & Resources & World Engine & \infra & Speedup \\
\midrule
Prepared-data training & 8 H100, 64 CPUs & 367.43 min & 296.90 min & $1.24\times$ \\
Anchor mining & 8 H100, 192 CPUs & 34.35 min & 18.88 min & $1.82\times$ \\
\bottomrule
\end{tabular}}
\caption{\textbf{Workload timings for VADv2.} Anchor-mining times are medians of three repetitions on the same 128 starts.}

\label{tab:world_speed}
\end{table*}

\begin{table*}[!htbp]
\centering\small
\setlength{\tabcolsep}{6pt}
\tablebox{%
\begin{tabular}{@{}lc|cc@{}}
\toprule
& \textbf{World Engine} & \multicolumn{2}{c}{\textbf{\infra{}}} \\
\midrule
Workload                  & Anchor mining       & \multicolumn{2}{c}{Online post-training} \\
Policy                    & Frozen VADv2        & \multicolumn{2}{c}{\aVLA{}} \\
Scene data / renderer     & nuPlan / MTGS       & \multicolumn{2}{c}{TF-PAI / NuRec} \\
Planning interval         & 0.5\,s              & \multicolumn{2}{c}{0.1\,s} \\
Plans scored per tick & 8,192               & \multicolumn{2}{c}{8} \\
Camera views              & 8                   & \multicolumn{2}{c}{6} \\
\midrule
GPUs                      & All 8               & All 64     & Rollout 40 only \\
Planning ticks per GPU per second   & 0.070               & 2.9        & 4.7 \\
Driving time (s) per GPU per second     & 0.035               & 0.29       & 0.47 \\
\bottomrule
\end{tabular}}
\caption{\textbf{Throughput of anchor mining and online post-training.}
Rates count every planning tick in simulation.}
\label{tab:world_throughput}
\end{table*}

\end{document}